\documentclass[11pt]{article}
\usepackage{amsmath}

\usepackage{tcolorbox}
\tcbuselibrary{listings, breakable, skins}

\usepackage[final]{acl}

\usepackage{times}
\usepackage{latexsym}
\usepackage{multirow}
\usepackage{pdfpages}

\usepackage[T1]{fontenc}
\usepackage[utf8]{inputenc}
\usepackage{fontawesome}
\usepackage{algorithm}
\usepackage{algpseudocode}

\usepackage{microtype}
\usepackage{xcolor}

\usepackage{inconsolata}

\usepackage{graphicx}
\usepackage{booktabs}
\usepackage{subcaption}

\title{Who Said What to Whom? \\ Recovering Conversation Structure in Videos \\via Audiovisual and Language Grounding}

\author{
 \textbf{Emilio Villa-Cueva\textsuperscript{1}}\thanks{Part of this work was carried out while EVC was a visiting student at the University of Michigan.},
 \textbf{Santiago Castro\textsuperscript{2}},
 \textbf{Rada Mihalcea\textsuperscript{3}},
 \textbf{Thamar Solorio\textsuperscript{1}}
\\
\\
 \textsuperscript{1} MBZUAI,
 \textsuperscript{2} Netflix,
 \textsuperscript{3} University of Michigan
 \\[1.0em]
\faGithub \hspace{0.1em} \texttt{\href{https://github.com/villacu/drafter-resolver-conversation}{github.com/villacu/drafter-resolver-conversation}}
}

\begin{document}
\maketitle
\begin{abstract}
We study conversation structure understanding in narrative videos (TV and films) by recovering who said what to whom: linking each utterance to a speaker face and estimating its addressee(s). We propose a framework that uses audiovisual features to link utterances to speaker identities and vision-language reasoning to refine speaker assignments and estimate addressees based on the video context. Our approach outperforms existing Vision-Language Models (+14.4 average absolute improvement compared to the best open-weights VLM) and Diarization-based approaches (+11.6 vs.\ the best system) for utterance attribution and addressee prediction (+11.9 vs.\ the best open-system). Finally, we show that providing models with structured dialogue that includes predicted speaker-role information positively impacts multimodal social reasoning on existing VLMs, including social-dynamics classification and Theory-of-Mind QA.
\end{abstract}

\section{Introduction}

\begin{figure}[!t]
    \centering
    \includegraphics[width=0.9\columnwidth]{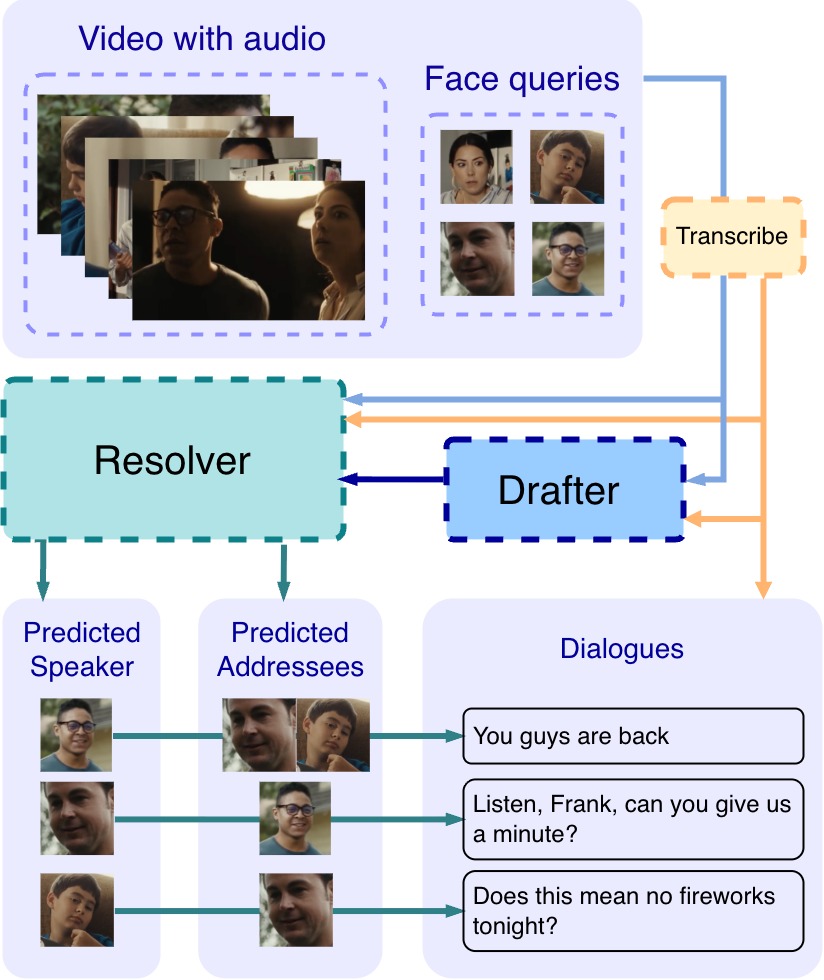}
    \caption{Overview of the task we address in this work. Our Drafter-Resolver framework receives a video and a set of query faces as input, and predicts both the speaker and the addressees for each utterance.}
    \label{fig:overview}
\end{figure}

%This ``who said what'' problem becomes central as AI systems are increasingly deployed to multimodally understand human interactions in video. 
Many video understanding tasks that require social understanding (e.g., understanding relationships, interpreting intentions, or tracking beliefs over time) implicitly rely on correctly grounding language in the conversational roles that produced it. In most cases, we task Vision-Language Models (VLMs) to solve this by jointly processing video and transcripts. However, evidence suggests most open-weight models still struggle to recover fine-grained conversational structure even from short video clips, scoring an accuracy in the range of 30\%--60\% for speaker recognition \cite{chang2025multimodal}.

%This issue could be due to model limitations arising from the training data, the architecture, or the input frame rate granularity. 
 
Challenges in successfully addressing "who said what to whom" include failures to recognize the same person reliably across frames \cite{zhang2025vlm2}, limitations in linking speech to the correct face when multiple people appear in the video \cite{chang2025multimodal}, and the large amount of tokens in the context when processing video clips, which also tends to amplify the previous issues \cite{,villa-cueva-etal-2025-moments}. As a result, even when transcripts are available, models can misattribute dialogue lines, preventing them from linking utterances to relevant visual cues (faces, gaze, gestures, actions), which are critical for social understanding in video.

Therefore, instead of expecting a general-purpose VLM to infer conversational roles directly from raw video (and to do so reliably over long clips), we propose generating the conversation structure as an explicit intermediate representation. Concretely, we aim to distill the audiovisual stream into a structured transcript that tags each utterance with (i) the speaker and (ii) the addressee(s). This structured transcript can then be provided to downstream VLMs as a compact representation of the interaction, making conversational roles available in text and enabling more stable grounding of language in interactions and scene evidence. Conceptually, our task can be viewed as an extension of speaker diarization to video. 
%We move from audio-only voice clustering to \textit{audiovisual} speaker grounding, where each utterance must be linked to a specific face identity rather than to an anonymous speaker cluster. Standard diarization pipelines produce clusters that are likely to correspond to the same speaker in a given audio track, rather than to grounded speaker identities in the video. Mapping speaker clusters onto on-screen speakers requires facial identity information, and diarization alone provides no mechanism for estimating addressees (i.e., who the utterance was directed to). In other words, d
Diarization targets ``whose voice is this?'' whereas our setting requires ``which on-screen speaker said this, and to whom in the scene was it addressed to?''

%Therefore, 
%our goal is to recover who says what to whom in videos, without utilizing speaker names or screenplays. G
Given a set of query faces representing the speakers in the clip, we aim to assign each utterance to the correct face identity, and estimate the addressee(s) of each utterance. Solving this requires integrating complementary signals: speech provides speaker-identity evidence even when a face is not visible, faces provide a stable on-screen identity anchor across auditory variation and a signal to link back to a query face,\footnote{In our setting, each speaker must appear on screen at least once, since face embeddings serve as the link between utterances and the provided query identities. Throughout this paper, ``speaker'' refers to a person who appears on screen at least once.} and the dialogue itself provides discourse constraints that can rule out implausible speaker assignments and support addressee inference. In this work, we make the following contributions:

\paragraph{(1) A method that jointly addresses open-set speaker grounding and addressee prediction.} Prior work has either separated voices anonymously (diarization) or grounded dialogue under a closed set of known character names. Our proposed Drafter-Resolver framework only uses a face snapshot per speaker as a reference and improves over the best open-weights VLM by +14.4 / +11.9 (speaker accuracy / addressee Macro F1) and the best diarization cascade by +11.6 / +25.1.

\paragraph{(2) Evidence that conversation structure is a useful representation for multimodal reasoning.} 
We find that predicted speaker and addressee roles improve social-dynamics classification (+11.7 average Macro F1), and speaker roles improve Theory-of-Mind QA in multi-speaker settings (+3.9 average accuracy). 

%We find that these tasks use this structure differently: relationship prediction depends on addressees, whereas ToM mostly benefits from speaker information.

%We show that speaker role information is an effective representation of multimodal conversations that improves multimodal social reasoning
%explicitly tagging transcripts with predicted speaker and addressee roles that improves
%tasks, including social-dynamics classification (+11.7 average Macro F1) and Theory-of-Mind QA (+3.9 average accuracy in multi-speaker settings). 
%Our findings demonstrate that providing information about the conversation structure alongside video and dialogue provides a practical and effective intermediate representation for multimodal social reasoning.

\section{Related Work} \label{sec:rel_work}
Recent work shows that end-to-end VLMs still struggle to reliably recover multi-party conversational roles from videos, and performance drops further when speaker names are not provided \cite{chang2025multimodal, inoue2025llm}. This suggests that retrieving conversational roles remains a bottleneck for downstream social intelligence and content understanding tasks, motivating us to build an explicit intermediate representation of dialogue structure. Audio-only diarization typically segments speech via VAD/segmentation, extracts embeddings \cite{dawalatabad2021ecapa,koluguri2022titanet}, and clusters detected segments \cite{mingote2024audio,pyannote}, but produces anonymous speaker clusters that are not grounded in visual identities and do not support addressee inference. Audiovisual diarization incorporates vision into the clustering process (typically via active-speaker cues), but its final output remains anonymized clusters, leaving identity grounding unresolved \cite{mingote2024audio}. 

Closer to our work, \citet{wang2025friends} studied dialogue grounding by linking utterances to faces using visual and textual context. However, their closed-set setting requires training on character names, does not explicitly use speaker-identity cues from speech to handle occluded or off-screen speakers, and does not address addressee prediction or downstream reasoning. Other work on social-deduction games focused on predicting speaking targets or pronoun referents for selected utterances in controlled, fixed-camera settings \citep{lee2024modeling,li2026omnimmsiidentityattributedsocialinteraction}. Our setting differs from theirs because we address open-domain narrative video with different camera shots and previously unseen speakers, predicting a structured transcript that includes a grounded speaker and potentially multiple addressees for every utterance, which downstream models can use directly.

\section{Methodology}

We aim to recover who says what to whom in video without assuming access to speaker names or screenplays. For a given video, we provide a set of query faces \(Q={q_1,\dots,q_K}\) associated with on-screen speakers and a transcript extracted through ASR. Our task is to (1) assign each dialogue utterance to one of these faces, and (2) estimate the addressee(s) of each utterance.

Prompting a VLM to perform this task would be a straightforward solution; however, as shown in Table \ref{tab:main_results} and in the work by \citet{chang2025multimodal},
%discussed in the previous section 
they struggle to solve it effectively.
%to recognize the same speaker faces across scenes, reliably link speech segments to faces when multiple people are visible, and scale to several-minute-long clips without memory growth becoming unmanageable. 
Therefore, we approach this task through two complementary components: specialist audiovisual encoders that produce initial identity markers
%and scale linearly with video length 
(\textit{Drafter}), and a language model that uses conversational context to refine and complete the structured prediction (\textit{Resolver}). The \textit{Drafter} makes decisions based on the audio and the faces associated with each utterance to group utterances likely to be from the same speaker and link them to their corresponding faces, while the \textit{Resolver} resolves inconsistencies in tags inferred from the conversation context and also predicts the addressee(s). Figure \ref{fig:overview} shows an overview of our framework.

\subsection{Drafter}\label{sec:drafter}

We first segment the clip into utterances and obtain timestamps that allow us to align each utterance with the relevant audio segment and the faces visible during that time window. Note that our research scope does not address VAD or segmentation; instead, it focuses on working with the extracted timestamps.

\paragraph{Extracting speech and face embeddings} For each utterance \(u_t\) with timestamp interval \([t,t+\delta]\), we extract two types of pretrained embeddings. First, we extract a speaker verification embedding \(S_t\) from the audio chunk aligned to \([t,t+\delta]\). For this, we use a pretrained speaker-verification model designed to capture speaker identity. Then, we extract face embeddings \(\{F_t^n\}^{N}\) for each visible face track\footnote{A detected sequence of face embeddings of the same individual in a camera shot.} \(n\) during the same utterance time interval. 

For each track, we 
%compute face-recognition embeddings and 
pool detected face embeddings across the utterance window. We use a pretrained face-recognition model rather than a general vision encoder, which provides an identity signal that is invariant to pose, lighting, and expression. Pre-trained models are reliable for our task because they were developed specifically to model faces and speech across scenes (See Appendix \ref{sec:fext}). %Since they have been developed specifically to model these features across scenes, they are reliable for our task.

\paragraph{Extracting fused face-speech embeddings} Speech and faces may fail in different cases (e.g., noisy audio, profile faces, occlusions). Therefore, we also learn a shared fused embedding \(Z_t\) that combines both modalities into a single identity representation of ``talking faces.'' This is done through a small fusion network \(M_z(\cdot)\) that takes \((S_t, F_t)\) and outputs \(Z_t\). We use a simple network with projection layers for each modality and a learnable gate that interpolates between the projected representations. Specifically, \(M_z(\cdot)\) is given by:

\begin{equation}
    M_z(F_i,S_i) = \sigma\left(\gamma N_s(S_i)+(1-\gamma)N_f(F_i)\right)
\end{equation}
where \(N_s\) and \(N_f\) are two-layer FFN networks that project features to a 256-dimensional vector, and \(\gamma\) is a learned interpolation scalar. Our setting is not a closed-set classification over known identities: as with speech and face features, we need to learn a representation space in which audiovisual utterances from the same person are close, and those from different people are separated. Hence, we train the fusing network via supervised contrastive learning \cite{khosla2020supervised}, which generates a representation suitable for clustering speakers in new videos with unseen identities. For specific implementation details, refer to Appendix \ref{sec:appx_fused}.

\paragraph{Self-tuning for multi-view clustering} After embedding extraction, each utterance has three complementary \textit{views} (embeddings) of speaker identity: speech-only \(S_t\), face-only \(F_t\), and a fused ``talking-face'' embedding \(Z_t\). Any one of these could work in clean cases; however, we hypothesize that the best cue varies over time: faces are most useful when the speaker is clearly visible, whereas speech remains more useful off-screen but can degrade in noisy or musical environments. Therefore, we combine them to leverage information from all three.

It is important to note that raw similarity scores are not directly comparable across embedding types, as they use different scales, so naively merging them can lead to one view dominating the others. This issue can be prevented by calibrating similarities within each view using a \textit{Self-Tuning} step based on neighborhood statistics, as described by \citet{zelnik2004self} and illustrated in Equation \ref{eq:self-tuning}, avoiding manual temperature tuning per embedding type. 
For each view \(v\), we compute calibrated affinity matrices \(S^{(v)}\), where entries in the matrix are given by:

\begin{equation}\label{eq:self-tuning}
    S^{(v)}_{i,j} = \exp \left(-\frac{(D^{(v)}_{i,j})^2}{d^{(v)}_{i}d^{(v)}_{j} + \epsilon}\right)
\end{equation}
where \(D^{(v)}_{i,j}\) is the pairwise cosine distance between features from utterances $i$ and $j$, and \(d_i,d_j\) are the q-nearest neighbor distances for each node. Once these calibrated similarity matrices have been computed, we obtain a final affinity matrix by averaging them:
\begin{equation}
    S =\frac{1}{|V|}\sum_{v}S^{(v)}
\end{equation}
Finally, we compute spectral clustering over the merged similarity matrix \(S\).
%\paragraph{Choosing the number of clusters} Let (\(K=|Q|\)) be the number of query faces (i.e., possible speakers in the video). In contrast to diarization, 
Merging different speakers is impossible to fix later, but splitting a single speaker across multiple clusters can be repaired during cluster-to-speaker assignment; therefore, we cluster into \(C \ge K\) groups and select \(C\) by sweeping a small range \(\left[K, 2K\right]\), choosing the value \(C\) with the highest silhouette score \cite{Rousseeuw1987}. For further details on this step, refer to Appendix \ref{sec:selftuning_appx}.

%\footnote{The silhouette score measures the similarity a data point is to its own cluster compared to others. As a reference-free quality metric, its useful to estimate whether a number of clusters is optimal such that each cluster is assigned to a single speaker.} \cite{Rousseeuw1987}. 

%We allow a larger number of clusters because merging different speakers is impossible to fix later, but splitting a single speaker across multiple clusters can be repaired during cluster-to-speaker assignment, since multiple clusters may map to the same query face.

%We do this for two main reasons: Over-clustering is safer than under-clustering at this stage. If we merge two different speakers too early, we cannot correct this in later steps (as discussed in the next section related to cluster-to-query face assignment). If we split one true speaker into two clusters, later steps can still reconcile them, as we allow each query face to be assigned to more than one utterance cluster \(C_i\).

\paragraph{Confidence-weighted cluster to speaker assignment} 

The final step of the Drafter assigns each utterance cluster to one of the query faces \(q_i\). For each utterance \(u_j\), we compute its cosine similarity to every query face and define its confidence as \(w_j=\max_i \mathrm{sim}(F_j,q_i)\), where \(F_j\) is the pooled face embedding for the utterance. For each cluster, we then sum the utterance-query similarities weighted by \(w_j\), assign the cluster to the query face with the highest weighted sum, and assign all utterances in the cluster that speaker label. Multiple clusters may map to the same query face, since the previous stage may over-cluster speakers. This weighting makes utterances with clean face-identity evidence contribute more, while reducing the contribution of noisy or ambiguous detections, such as those from crowded scenes. At the end of the Drafter stage, each \(q_i\) is associated with a set of utterances, giving an initial speaker label for every utterance. Appendix~\ref{sec:cw_algorithm} presents the full algorithm.

\subsection{Resolver}

The Drafter output is usable on its own for speaker attribution, but it does not leverage any language or visual cues from the conversation context that could 
%help detect many remaining errors. For instance, consider the following implausible exchange, with labels assigned by the Drafter":
% \begin{verbatim}
% “[S1] Can you open the door?”
% “[S2] There you go.”
% “[S2] Thank you!”
% “[S2] You are welcome!”    
% \end{verbatim}
%The third utterance in this example conversation is more likely to be spoken by S1 than S2. This example is simple and intended to convey our point: conversational cues, as well as visual cues, can 
provide evidence that is not captured by feature representation alone. These cues are also relevant for estimating the direction of the utterance (i.e., determining whom the utterance is addressed to). To handle this, we introduce the \textit{Resolver}, which for each utterance \(u_t\) extracts a local temporal window centered on it and prompts a VLM to perform two operations:

\textbf{(1) Speaker cleaning} ``\textit{Who is speaking this line?}'', using the dialogue context, the Drafter's predicted speaker labels, and the corresponding video frames. The model may override the Drafter's initial estimate when it is inconsistent with the available visual or conversational evidence.

\textbf{(2) Addressee estimation} ``\textit{Who is being directly addressed?}'', using the dialogue with corrected speaker labels and the corresponding video frames. The model is instructed to consider both visual signals, such as gaze direction and body orientation, and discourse signals, such as questions, imperatives, and replies, to identify one or more addressees.

We provide the model with the evidence from a \(\pm10s\) window segment using the prompt template in Appendix \ref{sec:Resolver_appx}, and require it to return a structured output containing its predictions. To allow the VLM to associate on-screen faces with their assigned \texttt{speaker\_id}, we include face bounding boxes in the video during the feature extraction step. 

The Resolver does not require fine-tuning, and leverages both the representational strengths of the Drafter and the reasoning ability of the VLM. As a result, the framework can benefit from stronger pretrained components (embeddings or VLM) as they become available. While this step is more computationally expensive than the Drafter, it operates only on a short temporal window around each utterance. This keeps computation linear in the number of utterances, making the overall pipeline still practical for long-form video while using multimodal reasoning where it is most useful. 

\section{Experimental Setting}

We first evaluate how well a system can (i) assign each utterance to the face of the correct on-screen speaker and (ii) estimate the addressee(s). Below, we describe the datasets, metrics, feature extractors, and baselines.

\subsection{Datasets}

We run experiments on two datasets from different domains. TV-MMPC \cite{chang2025multimodal} contains clips from popular TV shows (\textit{Friends, House M.D., The Big Bang Theory, and How I Met Your Mother}), with 4186 utterances in total. We also evaluate on a subset of MoMentS \cite{villa-cueva-etal-2025-moments}, a longer-form Multimodal Theory-of-Mind (ToM) dataset; for this subset, we annotate speaker and addressee labels for 1384 utterances (See Appendix \ref{sec:annotation}).

We select these datasets because they pose distinct challenges. TV-MMPC includes noisier audio (e.g., laugh tracks) and frequent multi-person shots, which make linking speech to faces more challenging. In contrast, MoMentS videos are longer (around 15 minutes) and often come from smaller productions, where actors are very unlikely to appear in the training data of common face and speaker recognition models. Following \citet{chang2025multimodal}, we report speaker attribution accuracy (\%) and Macro-F1 (\%) for addressee prediction (there may be more than one addressee per utterance).

\subsection{Implementation details}

 We use WhisperX to extract the utterances and timestamps \cite{bain2023whisperx}. As the audiovisual feature extractors for the Drafter, we use InsightFace \cite{insightface} for face embeddings and TitaNet \cite{koluguri2022titanet} for speaker-verification embeddings. We keep both encoders frozen, which makes it easy to swap in stronger extractors as they become available. See Appendix \ref{sec:fext} for further details on the feature encoders. For the Resolver, we use the Qwen3.5 27B model \cite{qwen3.5}. We additionally include predictions using Gemini 3 Flash as a closed-source Resolver, which we refer to as Resolver\(_{\text{CSS}}\).

\subsection{Baselines} \label{sec:baselines}

We compare against three baselines:

% \color{violet}
\paragraph{Vision Language Models} We evaluate six open-weight VLMs at different parameter scales and a proprietary model: Qwen2.5-Omni 7B \cite{xu2025qwen25omnitechnicalreport}, Qwen3-VL 8B/30-A3B \cite{bai2025qwen3vltechnicalreport}, Qwen3.5 9B/27B \cite{qwen3.5}, Gemma4 26B-A4B \cite{gemma4}, and Gemini 3 Flash \cite{gemini2025gemini3flash}. The setup is identical to the Resolver but without drafted speaker tags: models are provided with the timestamped transcript and unique-colored bounding boxes with \texttt{speaker\_id}, and prompted to predict both the speaker and the addressee for each utterance separately, including the surrounding context of \(\pm 10\) seconds. This baseline tests (1) the capabilities of general-purpose VLMs for this task, and (2) the need for the \textit{Drafter} stage in our framework.

\paragraph{LoRA-FT} We also evaluate a model with a fine-tuned LoRA \cite{hu2022lora} trained with utterance-level supervision for this task. We choose Qwen2.5-Omni 7B as our base model due to its audio-visual input capabilities (See Appendix \ref{sec:appx_experimental_setting} for more details on this implementation).

\paragraph{Diarization} We run a diarization system (both the state-of-the-art Community-1\footnote{\url{https://huggingface.co/pyannote/speaker-diarization-community-1}} and the commonly used PyAnnote 3.1\footnote{\url{https://huggingface.co/pyannote/speaker-diarization-3.1}} by \citet{pyannote}) and set the number of speakers to K, reflecting the number of on-screen speakers. 
For each segment, we detect all visible faces using the same face-embedding model as in our framework and match them to the closest query speaker identity. We then assign each diarized segment to the speaker whose face appears most frequently during that segment. As a simple but powerful heuristic, we take the next distinct predicted speaker as the addressee. 

\paragraph{Active-Speaker Detection (ASD)} We use the official pretrained checkpoint for LR-ASD \citep{liao2025lr} as a baseline for predicting speakers based on lip movements. For each utterance, we score every face track visible during its time window by its likelihood of being the active speaker, match each track to its closest query face using the same face-embedding model as our framework, and assign the utterance to the identity of the highest-scoring track. Addressees are predicted using the same next-speaker heuristic as the diarization baselines. Because LR-ASD relies on short-term alignment between lip movements and speech, it predicts each utterance independently and does not use the global face-speech co-occurrence that the Drafter uses.

\paragraph{Drafter-only} This is our pipeline without the Resolver stage. Speaker labels are taken directly from the drafter outputs, and addressees are predicted using the same heuristic described above. This baseline isolates the feature-based speaker prediction from the contribution of the VLM-based cleaning and addressee estimation.

\paragraph{Diarization+Resolver} We can also isolate the effect of the Resolver by replacing the Drafter with the strongest open baseline for speaker prediction (PyAnnote Community-1 diarization). Here, we take the speaker drafts from the diarization outputs and pass them to the Resolver, which uses the same model and prompt as in our proposed framework. This tests (1) whether the Resolver can successfully refine speaker drafts produced by a different system, and (2) the contribution of the Drafter's initial estimates over another draft source.

\section{Results for Conversation Structure Prediction} \label{sec:main_results}

\begin{table}[]
\centering
\resizebox{\columnwidth}{!}{%
\begin{tabular}{lllll}
\toprule
                     & \multicolumn{2}{l}{MoMentS-Subset} & \multicolumn{2}{l}{TV-MMPC} \\
\textit{System}                     & Speaker      & Addressee      & Speaker   & Addressee  \\
\midrule
Random                             & 22.8           & 20.4         & 24.4      & 28.1         \\
\midrule
Qwen2.5-Omni 7B                    & 40.6           & 33.0         & 29.6      & 27.4         \\
Qwen3-VL 8B                        & 38.6           & 43.0         & 35.7      & 34.4         \\
Qwen3.5 9B                         & 45.6           & 41.4         & 41.4      & 37.0         \\
\midrule
LoRA-FT               & 39.3          & 33.4        & 44.2      & 38.0 \\
\midrule
Gemma4 26B-A4B                     & 47.0           & 42.2         & 45.8      & 43.6         \\
Qwen3-VL 30B-A3B                   & 46.1           & 49.2         & 46.4      & 43.5         \\
Qwen3.5 27B                        & 59.6           & 52.6         & 61.2      & 54.8         \\
\midrule
PyAnnote Diarization               & 55.9           & 34.9         & 39.7      & 4.4          \\
PyAnnote Community                 & 63.1           & 43.1         & 63.3      & 38.0         \\
LR-ASD                 & 61.9           & 52.1         & 59.2      & 41.9         \\
\midrule
Diarization + Resolver & 65.8           & 61.3         & 67.7      & 57.9         \\
Drafter                            & 69.1           & 50.7         & 74.5      & 51.6         \\
Drafter + Resolver    & \textbf{73.1}           & \textbf{63.2}         & \textbf{76.5}      & \textbf{68.0}         \\
\midrule
Gemini 3 Flash                        & 74.8           & 72.1         & 84.4    & 71.3         \\
Drafter + Resolver\(_{\text{CSS}}\)   & \textbf{83.4}           & \textbf{81.0}         & \textbf{91.5}      & \textbf{82.5}         \\
\bottomrule
\end{tabular}%
}
\caption{Accuracy (\%) scores for \textit{Speaker} prediction and Macro F1 (\%) score for \textit{Addressee} estimation across both of our settings.}
\label{tab:main_results}
\end{table}

In this section, we report the performance of the proposed framework and analyze the contribution of different components. We first compare against baselines on both datasets; then, we ablate contributions from different design choices in the drafter to understand their importance.

\subsection{Performance on the test datasets}

The only trained component in our pipeline is the fusion network producing \(Z_i\). Because TV-MMPC is relatively small, we use a show-level cross-validation setup: we train on three shows and evaluate on the held-out show. For MoMentS, we train (Z) on TV-MMPC and evaluate directly on the MoMentS subset. We follow the same approach for training and evaluating LoRA-FT. This setup ensures that the identities (faces and voices) in the evaluation split are not present during training and tests generalization to unseen speakers. Table \ref{tab:main_results} shows that the \textit{Drafter-Resolver} framework outperforms Diarization, ASD, and open VLM baselines best across both datasets. Compared with the strongest diarization baseline, it improves speaker accuracy by 10.0 points on MoMentS and 13.2 points on TV-MMPC. The gap for addressee prediction is also substantial compared to the best open model, Qwen3.5-27B, improving by 10.6 and 13.2 points for MoMentS and TV-MMPC, respectively.

Most of the speaker-attribution improvement can be attributed to the Drafter, while the Resolver provides smaller speaker corrections but substantial addressee gains of 12.5 and 16.4 points. Even Gemini 3 Flash, a frontier model, benefits from the Drafter's initial predictions: using it as the Resolver\(_{\text{CSS}}\) outperforms the same model used end-to-end on both datasets for both speaker and addressee predictions. This suggests that proprietary VLMs still benefit from receiving feature-based identity drafts rather than reconstructing conversational roles from scratch. Finally, we observe that feature-level supervision transfers better across domains than utterance-level fine-tuning under our data budget. LoRA fine-tuning improves Qwen2.5-Omni on TV-MMPC but does not transfer to MoMentS, whereas the Drafter remains effective even when trained only on TV-MMPC.

 \color{black}

\begin{figure}
    \centering
    \includegraphics[width=0.9\linewidth]{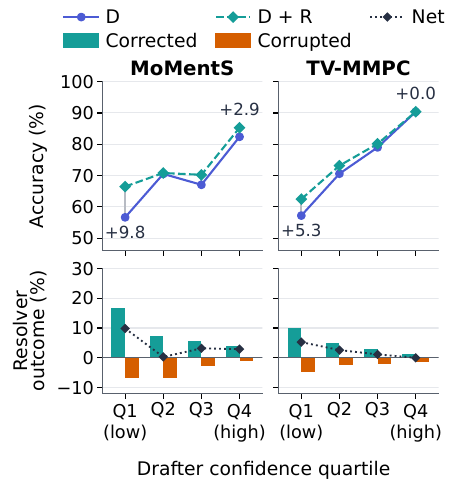}
    \caption{Accuracy across Drafter's confidence quartiles and correction/corruption rates.}
    \label{fig:drafter_resolver_at_confidence_levels}
\end{figure}

\begin{table}[]
\centering
\resizebox{\columnwidth}{!}{%
\begin{tabular}{lll}
\toprule
Ablations (Drafter)      & MoMentS-Subset & TV-MMPC     \\
\midrule
Full Drafter             & 69.1           & 74.5        \\
\midrule
w/o Confidence-Weighting (CW) & 67.0 (-2.1)      & 71.2 (-3.3) \\
w/o CW and \(C\geq K\)               & 64.9 (-4.2) & 71.3 (-3.2) \\
w/o Self-Tuning (ST)          & 60.3 (-8.8)    & 72.3 (-2.2) \\
w/o ST, CW and \(C\geq K\)  & 61.3 (-7.8) & 70.0 (-4.5)    \\
w/o Visual Embeddings (S only) & 58.1 (-11.0)     & 72.2 (-2.3) \\
w/o F only & 41.8 (-27.3)     & 64.2 (-10.3) \\
w/o S+F only & 62.5 (-6.6)     & 73.3 (-1.2) \\

\bottomrule
\end{tabular}%
}
\caption{Ablation results for different design choices in the Drafter. Scores report speaker attribution accuracy.}
\label{tab:ablations}
\end{table}

\subsection{Effect of different components}

Table \ref{tab:main_results} shows that the Drafter and Resolver are complementary. The Drafter already provides strong speaker assignments, while the Resolver improves the final output by using conversational context and visual cues to correct local attribution errors and infer addressees. 

To test whether the Resolver depends on our Drafter, we also run it on
speaker drafts produced by diarization. We observe that it improves speaker accuracy by 2.7 and 4.4 points on MoMentS and TV-MMPC, and addressee Macro F1 by 18.2 and 19.9 points over the next-speaker heuristic, indicating that the Resolver can refine speaker labels regardless of the system that produced them. Nevertheless, the Drafter still provides the strongest drafts: Drafter+Resolver outperforms Diarization+Resolver by 7.3 and 8.8 points in speaker accuracy and by 1.9 and 10.1 points in addressee Macro F1, with the Drafter alone already outperforming Diarization+Resolver in speaker attribution.

In Figure \ref{fig:drafter_resolver_at_confidence_levels}, we show correction rates and Accuracy per Drafter confidence quartile to understand where the Resolver helps the most. We first observe that the Drafter's accuracy is the lowest in utterances with low cluster-to-speaker assignment confidence. We find that these utterances where facial evidence is less reliable are also the ones where the Resolver corrects more errors. This is especially noticeable when no speaker is visible or when more than five speakers appear in the local context, where the Resolver achieves its largest net improvement.

Finally, Table \ref{tab:ablations} shows how each Drafter design choice contributes to performance. The effects are larger on MoMentS-Subset, where speakers have more utterances, appear under more varied lighting conditions, and are more likely to be unfamiliar to the pretrained face and speech encoders. Removing self-tuning or using only speech embeddings causes the largest drops. TV-MMPC is less sensitive to these ablations, likely because its clips are shorter and its cast is more widely represented in pretrained models.
\begin{figure*}
    \centering
    \includegraphics[width=0.9\linewidth]{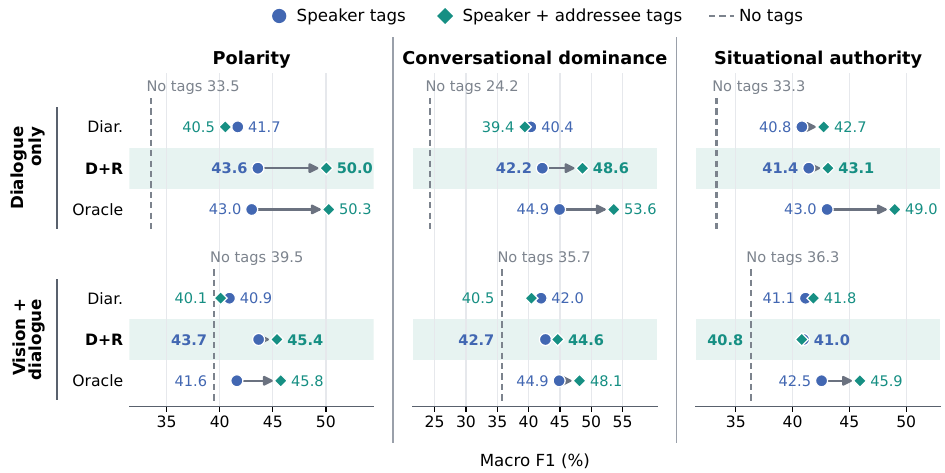}
    \caption{Average Macro F1 (\%) scores for the different Social Dynamics tasks evaluated across four models and three different speaker-role settings. \textit{Diar.} refers to the strong Diarization Baseline and \textit{D+R} refers to our proposed Drafer+Resolver framework. We present per model scores and paired analyses in Appendix \ref{sec:per_model_downstream}}.
    \label{fig:social_dynamics}
\end{figure*}

\section{The Effect of Structured Dialogue on Social Intelligence Tasks} \label{sec:moments_extrinsic}

To better understand \textit{when} the predicted conversation tags are most useful for \emph{downstream} social-intelligence reasoning, we evaluate on two tasks derived from the MoMentS-Subset films: (i) pairwise social-dynamics classification, and (ii) ToM multiple-choice QA.  These experiments probe whether adding explicit conversational structure (speaker and addressee roles) improves a VLM's ability to follow social interactions and connect dialogue to on-screen social cues more effectively.

We compare raw dialogue transcripts against transcripts with \emph{predicted} roles from the PyAnnote Community-1 Diarization Baseline and Addressee Assignment Heuristic (to which we refer here as \textit{Diarization}), transcripts with \emph{predicted}  roles from the proposed Drafter-Resolver (with Qwen3.5-27B as the Resolver for reproducibility), and an \textit{Oracle} setting using ground-truth speaker/addressee tags. The Oracle setting isolates the value of structured role annotations from prediction errors. 

We preprocess every clip by detecting faces and annotating per-frame bounding boxes with \texttt{speaker\_id}. This enables the evaluated model to ground textual mentions of speakers in the visual input and associate dialogue turns with the corresponding speaker faces.

For each setting, we evaluate four open-weight models: Qwen3-VL-8B, two Gemma4 variants (26B-A4B and E4B), and Qwen3.5-27B. We run each experiment with three random seeds and report average scores across models and runs. Complete per-model scores are provided in Appendix \ref{sec:per_model_downstream}.

% \subsection{Evaluation Tasks}
% \paragraph{Social dynamics}
\subsection{Social dynamics}

For each selected clip, we annotate three attributes for every pair of speakers that co-occur in the clip:

\textit{(1) Polarity.} Whether the relationship between \textit{speaker X} and \textit{speaker Y} is positive (e.g., friendly/romantic), negative (e.g., rivals/estranged), or neutral (e.g., acquaintances/coworkers).

\textit{(2) Conversational Dominance.} Who exerts greater conversational control during conversations in the clip (e.g., initiates or closes threads, redirects topics, elicits responses). This is a 3-way label: \{X higher, Y higher, tie\}.

\textit{(3) Situational Authority.} Authority granted by the situation, including institutional roles (police-civilian, teacher-student), familial roles (parent-child), or territorial control (host-guest). This is also a 3-way label: \{X higher, Y higher, tie\}.

Annotation is carried out by three independent annotators per sample, obtaining substantial agreement for the three labels (See Appendix \ref{sec:annotation} for further details). Overall, this yields 229 labeled speaker pairs across 9 films. We report Macro F1 (\%) for each attribute.

\paragraph{Results} Figure~\ref{fig:social_dynamics} shows that predicted roles improve polarity, conversational dominance, and situational authority over untagged transcripts in both input settings. The Drafter-Resolver tags perform better than the Diarization baseline, especially when addressees are provided (+9.5 Macro F1 on polarity and +9.2 on conversational dominance in the dialogue-only setting). Situational authority is an exception, with the two systems performing similarly (43.1 vs. 42.7) and showing a larger gap with Oracle, possibly requiring more precise estimates to benefit from conversation structure.

Therefore, we note that these tasks are more sensitive to the quality and availability of addressee information than to differences in speaker-tags. This does not mean that the Drafter does not contribute to this improvement, as the Resolver's addressee estimates depend on the drafted speaker labels. For Polarity and Conversational Dominance, we observe that the predicted roles already recover most of the Oracle benefit despite imperfect (73.1) speaker accuracy and (63.2) addressee Macro F1 on this subset. 
%Without role tags, adding video improves all three attributes 
%(+6.0, +11.5, +3.0). 
Finally, we find that with Drafter–Resolver speaker and addressee tags, the dialogue-only setting becomes the stronger configuration, where tagged dialogue alone also exceeds untagged vision+dialogue on every attribute. We hypothesize that much of the information for this task provided by raw video is conversational structure, which the tags now represent directly and using significantly less context.
%, making the models more effective at this task.

\subsection{Theory-of-Mind QA}

We evaluate on a subset of MoMentS multiple-choice questions that target mental-state reasoning from video and dialogue context. Because MoMentS questions refer to characters (speakers) via natural descriptions (e.g., `\textit{`Why is the man in blue lying to the child?}''), we reformat each question to use our anonymized \texttt{speaker\_id} references linked to faces (e.g., `\textit{`Why is [speaker 2] lying to [speaker 1]?}''). We follow the MoMentS evaluation protocol and report average accuracy using each question's focused temporal window context over 225 questions.

\begin{figure}
    \centering
    \includegraphics[width=0.9\linewidth]{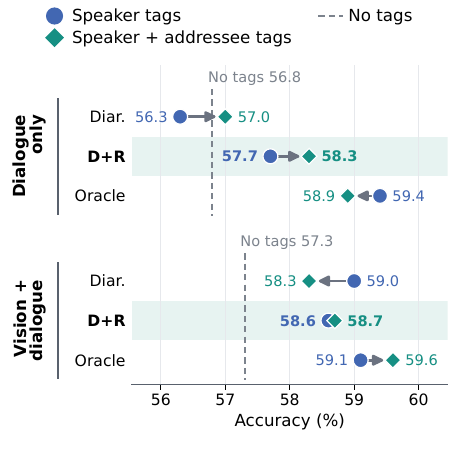}
    \caption{Mean accuracy \% in MoMentS ToM-QA across evaluated models under different configurations. For per-model accuracy, see Appendix \ref{sec:per_model_downstream}.}
    \label{fig:moments_tom_hiererachy}
\end{figure}

\paragraph{Results} In Figure \ref{fig:moments_tom_hiererachy}, we observe a pattern different from Social Dynamics: speaker tags account for essentially all of the gain (+0.9 dialogue-only, +1.3 with vision). Upon further analysis, we found that for questions whose context contains three or more visible characters, predicted speaker tags improve accuracy by 3.9 points, versus -0.4 for zero to two speakers (Table \ref{tab:tom-speaker-count-deltas}). Therefore, speaker attribution helps the most when the model must decide which of several plausible on-screen characters produced the evidence a question depends on. We observe this behavior in all evaluated systems, as shown in Appendix \ref{sec:per_model_downstream}.

\begin{table}[t]
\centering
\resizebox{\columnwidth}{!}{%
\begin{tabular}{llcc l cc}
\toprule
& & \multicolumn{2}{c}{\textbf{Dialogue only}}
& & \multicolumn{2}{c}{\textbf{Vision + dialogue}} \\
System & Tags
& $<3$ spk & $3+$ spk
& & $<3$ spk & $3+$ spk \\
\midrule
Diarization
& S
& $-1.4 \pm 4.1$
& $+0.6 \pm 2.0$
&
& $+1.2 \pm 2.0$
& $+2.6 \pm 1.7$ \\

Diarization
& S+A
& $-0.6 \pm 2.9$
& $+1.2 \pm 2.4$
&
& $+0.2 \pm 2.4$
& $+2.1 \pm 2.1$ \\
\midrule

D+R
& S
& $-0.3 \pm 2.2$
& $+2.6 \pm 1.7$
&
& $-0.4 \pm 2.3$
& $+3.9 \pm 2.4$ \\

D+R
& S+A
& $+0.9 \pm 3.1$
& $+2.4 \pm 1.9$
&
& $+0.8 \pm 2.1$
& $+2.5 \pm 2.6$ \\
\midrule

Oracle
& S
& $+1.4 \pm 1.6$
& $+4.4 \pm 2.8$
&
& $+0.1 \pm 2.8$
& $+4.5 \pm 3.4$ \\

Oracle
& S+A
& $+0.1 \pm 4.8$
& $+5.0 \pm 1.0$
&
& $+1.2 \pm 3.7$
& $+4.1 \pm 3.2$ \\
\bottomrule
\end{tabular}%
}
\caption{Change in Theory-of-Mind QA accuracy, in percentage points, relative to the no-tags setting, split by contexts with fewer than three speakers and contexts with three or more speakers. Values are the mean $\pm$ standard deviation across the four evaluated models.}
\label{tab:tom-speaker-count-deltas}
\end{table}

\subsection{Discussion of speaker role usefulness}

Across the two downstream tasks we evaluate, we show that the predicted speaker roles are a useful representation that serves a different function depending on the task. Social-dynamics attributes are properties of \textit{pairs} of characters, where the video interaction itself must be recovered to solve the task; thus, speaker+addressee tags account for most of the gain there. ToM questions mostly ask about a single character's mental state, and speaker tags instead act as a disambiguation mechanism when several characters appear speaking on-screen, resolving which on-screen character produced the verbal evidence a question may depend on. Speaker-only tags seem to help the most to resolve ambiguity.

\section{Conclusion}

We introduced a Drafter-Resolver framework for grounding dialogue in video by predicting conversation structure: identifying who said what to whom by linking each utterance to an on-screen speaker and estimating whom it addresses, without relying on speaker names or screenplays. By integrating audiovisual identity features with visual and conversational reasoning, the framework improves over diarization and end-to-end VLM baselines. Furthermore, we show that the predicted structure is a useful representation for two downstream social intelligence tasks in video: predicted speaker and addressee roles improve pairwise social-dynamics prediction, where tagged dialogue alone outperforms untagged video with dialogue, and predicted speaker tags improve multimodal ToM questions when several characters are present. We note that a gap between our prediction and the oracle speaker roles remains, suggesting that better role recovery can lead to further downstream improvements. To support further research in this topic, we release our code and annotations under a research-only license.

\section*{Limitations}

Identifying all unique characters in a video is a nontrivial problem beyond the scope of this work. Therefore, our method still requires a set of per-speaker face snapshots as input. This requirement also limits the scale of our downstream evaluations. For MoMentS, we evaluate on a subset because each clip must be manually processed to: (1) identify all unique characters and assign them a \texttt{speaker\_id}, (2) annotate each utterance with the correct \texttt{speaker\_id}, and (3) rewrite the QA examples so that character descriptions are linked to these speaker IDs. As a result, our downstream evaluation covers only a subset of the full MoMentS benchmark. 

Also, the current Drafter does not explicitly model active-speaker cues such as lip motion, which may collapse in settings when multiple faces co-occur in the same shot, such as the meeting-room scenarios studied by \citet{li2026omnimmsiidentityattributedsocialinteraction}. Hence, we do not compare with MMSI \cite{lee2024modeling} or Omni-MMSI \cite{li2026omnimmsiidentityattributedsocialinteraction} for two reasons: (1) the substantial difference between the domain of fixed-camera meeting room scenarios and our narrative video setting, and (2) structural differences between these methods and ours, where such methods require ground-truth speaker-tagged transcripts, body keypoints, or per-speaker audio references.

% \section*{Ethical Considerations}
% \color{red}
% \begin{itemize}
%     \item face recognition is biased to certain races
%     \item no other concerns
% \end{itemize}
% \color{black}

\bibliography{custom}
\clearpage
\appendix
\section{Appendix}
\subsection{Resolver Qualitative Analysis} \label{sec:Resolver_qualitative_examples}
\begin{figure*}[t]
    \centering

    \begin{subfigure}[t]{0.48\textwidth}
        \centering
        \includegraphics[width=\linewidth]{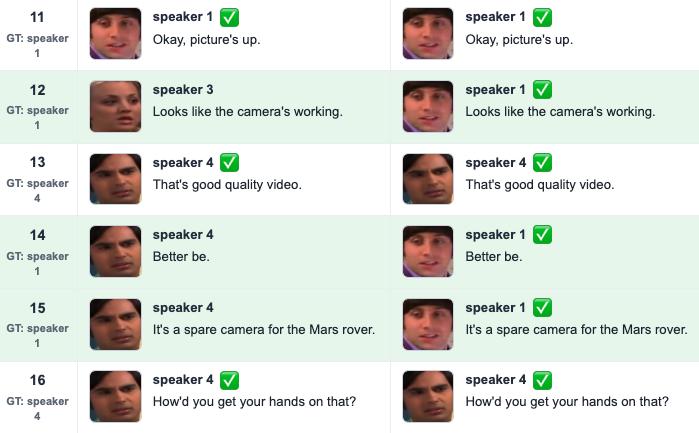}
        \caption{Sample from \textit{s06e08\_seg02\_clip\_15}}
        \label{fig:Resolver_qual_examples_1}
    \end{subfigure}
    \hfill
    \begin{subfigure}[t]{0.48\textwidth}
        \centering
        \includegraphics[width=\linewidth]{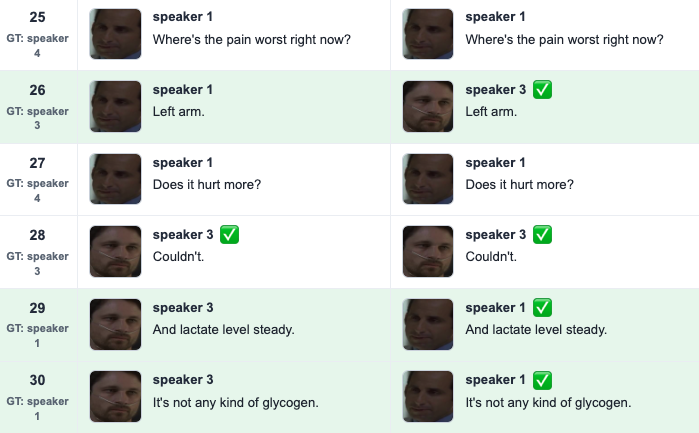}
        \caption{Sample from \textit{house\_s05e12\_seg02\_clip\_11}}
        \label{fig:Resolver_qual_examples_2}
    \end{subfigure}

    \vspace{0.5em}

    \begin{subfigure}[t]{0.48\textwidth}
        \centering
        \includegraphics[width=\linewidth]{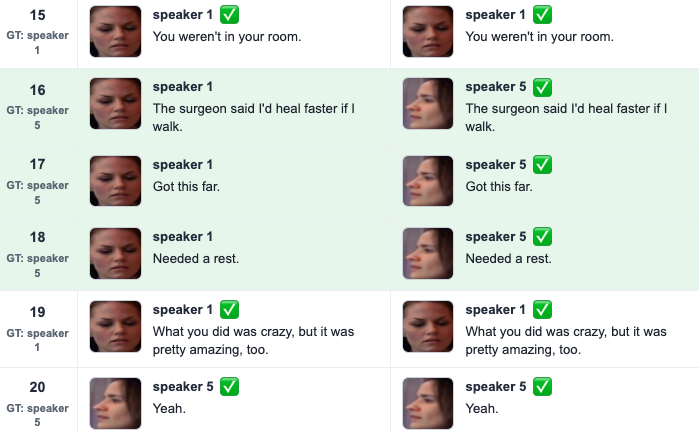}
        \caption{Sample from \textit{house\_s02e18\_seg02\_clip\_25}}
        \label{fig:Resolver_qual_examples_3}
    \end{subfigure}
    \hfill
    \begin{subfigure}[t]{0.48\textwidth}
        \centering
        \includegraphics[width=\linewidth]{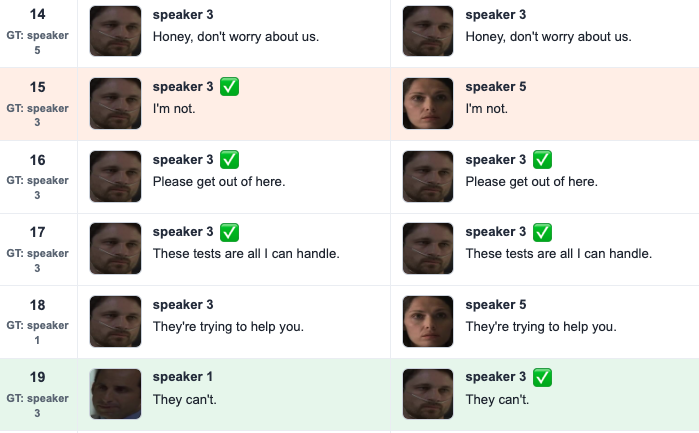}
        \caption{Sample from \textit{house\_s05e12\_seg02\_clip\_11} with a negative result.}
        \label{fig:Resolver_qual_examples_4}
    \end{subfigure}

    \caption{Examples where the Resolver modifies predicted speaker tags based on dialogue cues. In each example, the left dialogue tile shows the Drafter output, while the right tile shows the Resolver output. Green checkmarks indicate that the predicted tag matches the ground truth.}
    \label{fig:Resolver_qual_examples}
\end{figure*}

Figure \ref{fig:Resolver_qual_examples} presents four examples illustrating the Resolver's effect on dialogue segments from TV-MMPC. In most cases, dialogue cues help correct erroneous speaker assignments, as shown in Figures~\ref{fig:Resolver_qual_examples_1}, \ref{fig:Resolver_qual_examples_2}, and \ref{fig:Resolver_qual_examples_3}. However, these same cues can occasionally lead the Resolver to incorrectly modify a speaker assignment, as shown in Figure \ref{fig:Resolver_qual_examples_4}.

% \color{blue} Additionally, \textbf{we include four samples from TV-MMPC and a sample from the MoMentS subset annotated by the Drafter-Resolver system as supplementary material in the submission.} \color{black}

\subsection{Feature Extractors}\label{sec:fext}
All extracted embeddings, both face and speech, are \(\ell_2\)-normalized.

\paragraph{Face Embeddings}
For face recognition, we use the \verb|buffalo_l| model from the InsightFace\footnote{\url{https://github.com/deepinsight/insightface}} library. The encoder is kept frozen. We set the detector size to 640 and detect faces larger than \(30 \times 30\) pixels while sampling the video at 12 frames per second. For contrastive training, we detect and assign query faces using a simple embedding-similarity threshold of 0.4. This produces a set of timestamped face embeddings over the full clip. During training, each utterance is represented using pooled embeddings from ground-truth speaker faces only; during inference, we pool all detected faces within the utterance window.

\paragraph{Speaker Embeddings}
For speaker verification, we use TitaNet-Large\footnote{\url{https://huggingface.co/nvidia/speakerverification_en_titanet_large}}. This encoder is also kept frozen.

\subsection{Prompt for \textit{Resolver}}\label{sec:Resolver_appx}
\begin{tcblisting}{
  breakable,
  colback=gray!5,
  colframe=gray!40,
  title=System prompt,
  listing only,
  listing options={
    basicstyle=\small\ttfamily,
    breaklines=true,
    breakatwhitespace=true,
    columns=fullflexible,
    keepspaces=true,
  }
}
You are analyzing a conversation. Below you see the full conversational context, but you need to analyze ONLY the utterance marked with "TARGET".

Full Conversation Context:
{chr(10).join(context_subtitles)}

ANALYZE ONLY THIS TARGET UTTERANCE:
Line {tgt_line['index']}: "{tgt_line['text']}" (Time: {tgt_line['start']}-{tgt_line['end']}s)

You have been provided with initial estimates of the speaker for this utterance, but it may be incorrect. Use the visual information from the video and conversational cues to determine the following:
For this specific utterance, determine:
1. **Speaker**: Who is speaking this line (If the initial estimate is incorrect, correct it)?
2. **Addressees**: Who is being directly addressed? (Use eye contact, body orientation, dialogue context, reactions)

Provide your answer in this exact JSON format:
{{
    "index": {tgt_line['index']},
    "speaker": "speaker 1",
    "addressees": ["speaker 2", "speaker 3"],
}}

You must choose speaker names from the participants shown in the face bounding boxes of the video. Use "none" for empty addressees/side_participants if applicable.
\end{tcblisting}

\subsection{Training Fusing Network}\label{sec:appx_fused}

When training the fusing network, we keep both the face and speech encoders frozen. We optimize only the two projection layers, which map each modality to a 256-dimensional space, along with the learnable fusion gate. We train these layers using the supervised contrastive loss defined in Equation \ref{eq:contrastive_loss}.

\begin{equation}
\resizebox{0.9\columnwidth}{!}{$
\begin{aligned}
\mathcal{L}
&=
\frac{1}{|B|}
\sum_{i=1}^{B}
\frac{-1}{|P(i)|}
\sum_{p \in P(i)}
\log\!
\frac{
\exp(\mathbf{z}_i^\top \mathbf{z}_p / \tau)
}{
\sum_{\substack{a=1 \\ a \neq i}}^{B}
\exp(\mathbf{z}_i^\top \mathbf{z}_a / \tau)
}.
\end{aligned}
$}
\label{eq:contrastive_loss}
\end{equation}

Here, \(P(i)\) denotes the set of other utterances spoken by the same speaker as utterance \(i\). We set the temperature to \(\tau = 0.05\) and train the fusion network for two epochs with a learning rate of \(1 \times 10^{-3}\). Positive pairs are constructed using utterances from the same speaker within the same clip, while negative pairs are drawn from different speakers in that clip. We do not mix samples across clips, since the same actor may appear in multiple clips under different speaker identifiers.

\subsection{Experimental Setting of Language Models}\label{sec:appx_experimental_setting}
All experiments are run on a single NVIDIA RTX PRO 6000 Blackwell GPU. Language models are deployed via vLLM~\cite{vllm_kwon2023efficient}, using a decoding temperature of 0.7 for models from the Qwen family \cite{qwen3.5,bai2025qwen3vltechnicalreport,xu2025qwen25omnitechnicalreport} and 1.0 for Gemma 4 \cite{gemma4}, following the values recommended by their respective authors. The number of frames (sampled uniformly) also depends on the model family, as different models process video information differently; for models in the Qwen family, videos are sampled at 2 frames per second, while Gemma 4 requires videos to be discretized into 32 frames. 

For the LoRA fine-tuning of the Qwen2.5-Omni-7B model, we train the model to predict batches of 5 utterances at once. This is because we observed slightly better performance than predicting one utterance at a time. We train for two epochs with a batch size of 8 and a learning rate of \(2\times 10^{-4}\). The LoRA hyperparameters are set to \(r=16\) and \(\alpha=32\).

\subsection{Analysis on Cluster quality}

\begin{table}[]
\centering
\resizebox{0.9\columnwidth}{!}{%
\begin{tabular}{lll}
\toprule
                     & MoMentS-Subset & TV-MMPC     \\
                     & Cluster-Acc    & Cluster-Acc \\
\midrule
PyAnnote Diarization & 68.1          & 46.5        \\
PyAnnote Community   & 74.9          & 75.2      \\
\midrule
S                    & 70.38          & 87.6       \\
Drafter (Z+S+F)      & \textbf{78.83}          & \textbf{89.59}      \\
\bottomrule
\end{tabular}%
}
\caption{Cluster quality estimation with an oracle cluster-face assignment by assigning clusters to the ground-truth speaker with the most occurrences across clusters.}
\label{tab:cluster_oracle}
\end{table}

In this section, we analyze whether the remaining errors arise from the clustering itself or from linking clusters to query faces. To do so, we evaluate an oracle cluster-to-face mapping: each predicted cluster is assigned to the ground-truth speaker that appears most frequently among its utterances. This oracle leaves clustering unchanged and removes only the cluster-to-face linking errors, reflecting a better measure of cluster quality. Results in Table \ref{tab:cluster_oracle} show a significant increase (+10pts for all settings) under the oracle mapping, which indicates that a substantial portion of the remaining errors is due to cluster-to-face linking rather than cluster formation. This makes cluster-to-face assignment an important bottleneck of the drafter stage and a target for future improvements.

To explain this gap, we analyze failure cases and find that most errors arise from either missing lip-motion evidence or missing common-sense constraints. For instance, when two or more speaker faces frequently co-occur within the same shot, the system can struggle to disambiguate faces and assign the correct speaker. This limitation could be mitigated by explicitly detecting active speaking cues (e.g., lip motion) or by incorporating a reasoning process that rules out implausible voice-to-face pairings (e.g., matching a young female voice to a young male face). We view these as promising directions for future work.

\subsection{Details for Self-Tuned Multi-View Clustering} \label{sec:selftuning_appx}

For each clip, we construct pairwise cosine-distance matrices over utterances for \(S,F\) and \(Z\) embeddings (which we refer to as \textit{views} in this section). We then perform a small sweep over both the local neighborhood size (\(q\)) used for self-tuning and the number of output clusters \(K\) (As described in Section \ref{sec:drafter}). For each neighborhood value \((q \in {8,\ldots,16})\), each view \(v\) is converted into a locally scaled affinity matrix \(S^{(v)}\): the scale for utterance (i) is set to its distance to the (q)-th nearest neighbor, and pairwise affinities are computed with a self-tuning Gaussian kernel. We sparsify these affinities using mutual (q)-nearest-neighbor edges, normalize them, and average the resulting affinity matrices across views (\(S=\sum_v{S^{(v)}}/|V|\)) to obtain a single fused affinity matrix S. 

Then we apply Spectral Clustering to the normalized Laplacian of this fused matrix. Rather than fixing the number of clusters to the number of query speakers \(K\), we sweep \((C \in [K,2K])\), since generating more clusters than speakers can later be fixed by mapping multiple clusters to the same query face. Each \((q,C)\) setting produces a candidate clustering, so we select the candidate with the highest silhouette score\footnote{The silhouette score measures the similarity of a data point to its own cluster compared to others. As a reference-free quality metric, its useful to estimate whether a number of clusters is optimal such that each cluster is assigned to a single speaker.} measured in the learned fused embedding space. This approach avoids the need to tune the self-tuning scale or the cluster count for each video and encourages compact clusters that are well-separated in the audiovisual identity space.

\subsection{Confidence-Weighted Algorithm}\label{sec:cw_algorithm}

In Algorithm \ref{alg:conf_assign}, we describe the confidence-weighting process used to assign clusters to speakers' query faces.

\begin{algorithm}
\caption{Confidence-Weighted Face-Anchor Assignment}
\label{alg:conf_assign}
\begin{algorithmic}[1]
\Require Cluster labels $\{l_j\}_{j=1}^{B}$,
         speaker queries $\{\mathcal{q}_i\}_{i=1}^{S}$ (sets of face embeddings),
         utterance face embeddings $\{F_j\}_{j=1}^{B}$ (L2-normalized)
\Ensure  Per-utterance speaker predictions $\{\hat{s}_j\}_{j=1}^{B}$

\For{each utterance $j \in \{1, \dots, B\}$}
    \State $\mathrm{sim}_{j,i} \leftarrow F_j^\top \mathbf{q}_i \quad \forall s$
    \State $\mathrm{conf}_j \leftarrow \max_i\; \mathrm{sim}_{j,i}$
\EndFor

\For{each cluster $c \in \text{unique}(\{l_j\})$}
    \State $\mathcal{R}_c \leftarrow \{j : l_j = c\}$
    \State $\mathrm{score}_c(i) \leftarrow \sum_{j \in \mathcal{R}_c} \mathrm{conf}_j \cdot \mathrm{sim}_{j,i} \quad \forall s$
    \State $\hat{s}_c \leftarrow \arg\max_i\; \mathrm{score}_c(i)$
\EndFor

\For{each utterance $j \in \{1, \dots, B\}$}
    \State $\hat{s}_j \leftarrow \hat{s}_{l_j}$
\EndFor
\end{algorithmic}
\end{algorithm}

\subsection{Annotation of MoMentS}\label{sec:annotation}
Each utterance is annotated with \textit{Speaker} and \textit{Addressee} tags corresponding to a \textit{speaker\_id} associated with a query face in the MoMentS subset \cite{villa-cueva-etal-2025-moments}. \textit{Speaker} Tags annotated by a single annotator, who is a co-author of this paper. Since \textit{Adressee} tags can be subjective, we have three independent annotators annotate each utterance, and we aggregate the results through majority voting. For addressee estimation, we obtain a Fleiss \(\kappa=0.864\) (almost perfect agreement), and at least two annotators produce the exact same addressee set in 96.2\% of utterances. We aggregate \textit{Addressee} tags by majority vote, and in the remaining 3.8\% of cases where disagreement exists (which in all cases corresponds to multi-addressee settings), we keep the minimum shared set marked by at least two annotators. For both conversational role tags, we follow annotation guidelines from \cite{chang2025multimodal}.

For the social dynamics data, we split each clip into two subclips to address the within-clip variation and annotate the speaker pairs that appear in each subclip with the same three annotators following the guidelines attached to this work. For all three labels we obtain substantial-agreement, with Fleiss \(\kappa_{\text{Polarity}}= 0.665\) (unanimous in 79.9\% of cases), Fleiss \(\kappa_{\text{Conv. Dominance}}= 0.623\) (unanimous in 78.2\%), and Fleiss \(\kappa_{\text{Situational Authority}}=  0.727\) (unanimous in 83.8\%). Only 3.7\% of the samples show complete three-way disagreement, so we discard these pairs and keep the remaining 96.3\%, which we aggregate to create the final evaluation set. Annotators were hired through Prolific at 25 GBP/hr; all were between 25 and 30 years old and were originally from Vietnam, the UK, and Mexico. Annotation for MoMentS was approved by an Institutional Review Board.

The selected subset of MoMentS consists of all the items from the following short films \texttt{"A SECRET JOURNEY", "ALEX", "FATHER FIGURE", "BABY MINE", "A GIRL AND HER GUN", "GAME", "ALWAYS REMEMBER ME", "ANOTHER CANCER MOVIE", and "DOESN'T FALL FAR"}, which total 225 questions. The dataset and specific questions are available in the official repository\footnote{\url{https://github.com/villacu/MoMentS}}. The statistics for the evaluated video (length, number of speakers, and number of utterances), is presented in Table \ref{tab:moments_subset_statistics}.

\begin{table}[]
\centering
\resizebox{0.7\columnwidth}{!}{%
\begin{tabular}{ll}
\toprule
Metric                 & Mean ± SD       \\
\midrule
Video length (minutes) & 14.3 ± 3.5    \\
Utterances per video   & 153.8 ± 100.8 \\
Query faces per video  & 5.1 ± 2.0    \\
\bottomrule
\end{tabular}%
}
\caption{Statistics of the evaluated MoMentS-Subset videos.}
\label{tab:moments_subset_statistics}
\end{table}

\subsection{Data Demographics}
Both evaluation datasets consist of English-language content from predominantly Western productions: TV-MMPC draws from four U.S. television series (Friends, House M.D., The Big Bang Theory, How I Met Your Mother), and the MoMentS subset consists mostly of English-language short films from Western filmmaking traditions. The pretrained face and speaker encoders we use (InsightFace, TitaNet) are similarly trained on data skewed toward this demographic. Reported performance may therefore not transfer to videos in other languages, accents, or cultural conventions, and broader evaluation remains important future work.

\subsection{Per-model Downstream Evaluation Scores}\label{sec:per_model_downstream}

In Table \ref{tab:downstream-per-model} we present performance metrics across 3 runs for each of the 224 evaluated \textit{model-setting-task} configurations. Overall, this amounts to 672 experiments that we summarize in Section \ref{sec:moments_extrinsic}. %Additionally, we report mean accuracy improvement under different on-screen speakers for ToM-QA in Table \ref{tab:tom-speaker-count-deltas}.

\begin{table*}[]
\centering
\resizebox{1.99\columnwidth}{!}{%
\begin{tabular}{lllcc l cc l cc l cc}
\toprule
& & & \multicolumn{2}{c}{\textbf{Polarity}}
& & \multicolumn{2}{c}{\textbf{CD}}
& & \multicolumn{2}{c}{\textbf{SA}}
& & \multicolumn{2}{c}{\textbf{ToM}} \\
Model & System & Tags
& T & VT
& & T & VT
& & T & VT
& & T & VT \\
\midrule
Gemma4 26B-A4B  & NA               & NA                & $30.2 \pm 1.8$ & $42.0 \pm 1.9$ &  & $13.5 \pm 1.1$ & $37.2 \pm 1.2$ &  & $35.0 \pm 1.3$ & $34.8 \pm 0.6$ &  & $59.9 \pm 0.7$ & $63.6 \pm 0.4$ \\
Gemma4 26B-A4B  & Diarization      & Speaker           & $39.5 \pm 1.2$ & $43.1 \pm 0.9$ &  & $37.6 \pm 1.1$ & $34.9 \pm 0.3$ &  & $39.1 \pm 1.7$ & $38.3 \pm 0.5$ &  & $61.3 \pm 0.8$ & $65.6 \pm 0.7$ \\
Gemma4 26B-A4B  & Diarization      & Speaker+Addressee & $43.7 \pm 0.6$ & $40.1 \pm 1.3$ &  & $39.3 \pm 0.8$ & $39.0 \pm 0.2$ &  & $45.0 \pm 0.8$ & $43.1 \pm 0.1$ &  & $60.1 \pm 0.3$ & $65.8 \pm 1.9$ \\
Gemma4 26B-A4B  & Drafter+Resolver & Speaker           & $38.2 \pm 0.2$ & $47.4 \pm 1.3$ &  & $36.5 \pm 1.7$ & $41.3 \pm 1.5$ &  & $39.4 \pm 1.2$ & $39.1 \pm 1.2$ &  & $62.2 \pm 2.0$ & $64.9 \pm 1.2$ \\
Gemma4 26B-A4B  & Drafter+Resolver & Speaker+Addressee & $49.9 \pm 1.4$ & $53.6 \pm 1.0$ &  & $48.8 \pm 1.6$ & $49.3 \pm 1.1$ &  & $45.6 \pm 1.4$ & $41.8 \pm 1.0$ &  & $64.1 \pm 1.3$ & $65.0 \pm 0.3$ \\
Gemma4 26B-A4B  & Oracle           & Speaker           & $41.4 \pm 1.5$ & $48.0 \pm 1.4$ &  & $40.4 \pm 1.1$ & $45.0 \pm 1.2$ &  & $47.6 \pm 0.4$ & $44.8 \pm 0.4$ &  & $62.8 \pm 1.0$ & $65.6 \pm 0.7$ \\
Gemma4 26B-A4B  & Oracle           & Speaker+Addressee & $47.2 \pm 1.0$ & $53.4 \pm 1.6$ &  & $50.6 \pm 0.8$ & $53.5 \pm 2.0$ &  & $48.5 \pm 1.5$ & $50.1 \pm 0.5$ &  & $65.0 \pm 1.4$ & $67.0 \pm 1.1$ \\
\midrule
Gemma4 E4B   & NA               & NA                & $36.9 \pm 1.2$ & $38.5 \pm 2.0$ &  & $30.4 \pm 0.5$ & $29.2 \pm 0.6$ &  & $31.0 \pm 1.1$ & $31.7 \pm 1.5$ &  & $47.0 \pm 1.0$ & $40.0 \pm 1.8$ \\
Gemma4 E4B   & Diarization      & Speaker           & $40.0 \pm 0.8$ & $36.6 \pm 1.0$ &  & $40.9 \pm 0.5$ & $40.9 \pm 1.5$ &  & $34.2 \pm 1.8$ & $35.4 \pm 1.1$ &  & $44.7 \pm 0.9$ & $43.3 \pm 1.4$ \\
Gemma4 E4B   & Diarization      & Speaker+Addressee & $34.2 \pm 3.1$ & $31.1 \pm 0.9$ &  & $35.2 \pm 0.8$ & $31.6 \pm 2.7$ &  & $34.8 \pm 1.2$ & $33.8 \pm 0.7$ &  & $47.3 \pm 0.9$ & $38.5 \pm 1.6$ \\
Gemma4 E4B   & Drafter+Resolver & Speaker           & $42.8 \pm 4.7$ & $39.1 \pm 1.0$ &  & $40.4 \pm 1.2$ & $35.3 \pm 2.8$ &  & $39.0 \pm 1.4$ & $36.1 \pm 1.9$ &  & $46.7 \pm 0.9$ & $40.4 \pm 1.5$ \\
Gemma4 E4B   & Drafter+Resolver & Speaker+Addressee & $44.3 \pm 2.8$ & $38.9 \pm 1.0$ &  & $42.0 \pm 1.2$ & $38.3 \pm 0.9$ &  & $36.6 \pm 0.7$ & $34.7 \pm 0.8$ &  & $47.0 \pm 0.3$ & $41.0 \pm 3.0$ \\
Gemma4 E4B   & Oracle           & Speaker           & $36.8 \pm 3.6$ & $35.2 \pm 2.0$ &  & $38.8 \pm 1.8$ & $37.3 \pm 1.8$ &  & $36.0 \pm 3.0$ & $36.1 \pm 1.1$ &  & $48.7 \pm 1.6$ & $40.4 \pm 1.3$ \\
Gemma4 E4B   & Oracle           & Speaker+Addressee & $45.4 \pm 1.7$ & $39.6 \pm 2.1$ &  & $48.8 \pm 1.6$ & $40.7 \pm 0.9$ &  & $43.9 \pm 1.4$ & $39.7 \pm 2.3$ &  & $46.4 \pm 1.9$ & $41.0 \pm 0.3$ \\
\midrule
Qwen3-VL 8B  & NA               & NA                & $29.4 \pm 1.3$ & $39.8 \pm 1.7$ &  & $30.2 \pm 1.1$ & $37.2 \pm 0.4$ &  & $34.8 \pm 0.7$ & $37.7 \pm 1.0$ &  & $52.9 \pm 0.4$ & $55.7 \pm 0.5$ \\
Qwen3-VL 8B  & Diarization      & Speaker           & $37.7 \pm 2.2$ & $39.2 \pm 0.1$ &  & $35.7 \pm 1.1$ & $44.1 \pm 2.1$ &  & $35.8 \pm 3.3$ & $40.2 \pm 1.9$ &  & $54.2 \pm 0.8$ & $58.2 \pm 1.2$ \\
Qwen3-VL 8B  & Diarization      & Speaker+Addressee & $37.5 \pm 0.9$ & $42.5 \pm 0.9$ &  & $37.9 \pm 1.1$ & $48.8 \pm 3.3$ &  & $37.2 \pm 0.2$ & $42.0 \pm 1.9$ &  & $54.5 \pm 0.5$ & $59.1 \pm 1.2$ \\
Qwen3-VL 8B  & Drafter+Resolver & Speaker           & $42.3 \pm 0.5$ & $44.6 \pm 0.6$ &  & $47.9 \pm 2.4$ & $46.0 \pm 0.9$ &  & $39.9 \pm 0.7$ & $38.7 \pm 1.9$ &  & $54.8 \pm 1.1$ & $59.1 \pm 0.8$ \\
Qwen3-VL 8B  & Drafter+Resolver & Speaker+Addressee & $48.3 \pm 1.4$ & $39.5 \pm 2.1$ &  & $52.5 \pm 1.0$ & $42.0 \pm 1.3$ &  & $40.5 \pm 0.9$ & $37.7 \pm 1.1$ &  & $54.8 \pm 0.7$ & $57.8 \pm 0.4$ \\
Qwen3-VL 8B  & Oracle           & Speaker           & $44.8 \pm 0.6$ & $40.3 \pm 0.9$ &  & $50.5 \pm 3.7$ & $47.4 \pm 2.7$ &  & $39.6 \pm 0.8$ & $41.3 \pm 1.9$ &  & $56.1 \pm 0.3$ & $60.7 \pm 0.9$ \\
Qwen3-VL 8B  & Oracle           & Speaker+Addressee & $43.5 \pm 1.2$ & $40.6 \pm 0.7$ &  & $51.7 \pm 0.8$ & $44.3 \pm 1.9$ &  & $46.1 \pm 1.1$ & $41.0 \pm 1.1$ &  & $56.7 \pm 0.3$ & $58.8 \pm 0.7$ \\
\midrule
Qwen3.5 27B  & NA               & NA                & $37.5 \pm 2.7$ & $37.6 \pm 3.7$ &  & $22.5 \pm 4.1$ & $39.2 \pm 1.5$ &  & $32.5 \pm 3.3$ & $40.9 \pm 4.4$ &  & $67.6 \pm 2.8$ & $69.1 \pm 0.4$ \\
Qwen3.5 27B  & Diarization      & Speaker           & $49.6 \pm 3.2$ & $44.6 \pm 1.4$ &  & $47.2 \pm 0.4$ & $48.0 \pm 2.7$ &  & $54.1 \pm 1.4$ & $50.6 \pm 0.6$ &  & $64.7 \pm 1.1$ & $69.0 \pm 1.7$ \\
Qwen3.5 27B  & Diarization      & Speaker+Addressee & $46.7 \pm 4.1$ & $46.6 \pm 0.9$ &  & $45.1 \pm 0.2$ & $42.4 \pm 1.9$ &  & $54.0 \pm 3.6$ & $48.5 \pm 3.3$ &  & $65.9 \pm 2.1$ & $69.6 \pm 1.0$ \\
Qwen3.5 27B  & Drafter+Resolver & Speaker           & $51.1 \pm 1.7$ & $43.5 \pm 3.5$ &  & $44.0 \pm 0.8$ & $48.2 \pm 2.2$ &  & $47.4 \pm 1.3$ & $50.0 \pm 1.0$ &  & $67.0 \pm 0.5$ & $69.9 \pm 1.0$ \\
Qwen3.5 27B  & Drafter+Resolver & Speaker+Addressee & $57.6 \pm 1.2$ & $49.5 \pm 5.3$ &  & $51.2 \pm 3.8$ & $49.0 \pm 4.4$ &  & $49.7 \pm 0.8$ & $49.1 \pm 1.3$ &  & $67.4 \pm 1.3$ & $71.1 \pm 0.8$ \\
Qwen3.5 27B  & Oracle           & Speaker           & $49.0 \pm 2.5$ & $43.0 \pm 3.1$ &  & $50.0 \pm 3.9$ & $49.8 \pm 2.9$ &  & $49.0 \pm 0.1$ & $48.0 \pm 2.8$ &  & $69.9 \pm 2.1$ & $69.8 \pm 2.4$ \\
Qwen3.5 27B  & Oracle           & Speaker+Addressee & $65.0 \pm 0.4$ & $49.4 \pm 2.0$ &  & $63.3 \pm 1.5$ & $54.0 \pm 2.2$ &  & $57.5 \pm 1.6$ & $52.9 \pm 2.3$ &  & $67.4 \pm 1.8$ & $71.6 \pm 0.8$ \\
\bottomrule
\end{tabular}%
}
\caption{Average performance over 3 runs for each evaluated model under different settings. We report Macro F1 (\%) for Polarity, Conversational Dominance (\textbf{CD}), and Situational Authority (\textbf{SA}), and accuracy (\%) for Theory-of-Mind (\textbf{ToM}) QA. Values are mean $\pm$ standard deviation.}
\label{tab:downstream-per-model}
\end{table*}

\section{Licenses}
Our code and trained fusion network will be released under a research-only license (CC BY-NC 4.0\footnote{\url{https://creativecommons.org/licenses/by-nc/4.0/}}). Pretrained models (Qwen3.5 \cite{qwen3.5}, InsightFace \cite{insightface}; TitaNet \cite{koluguri2022titanet}; WhisperX \cite{bain2023whisperx}) and evaluation datasets (TV-MMPC \cite{chang2025multimodal}, MoMentS \cite{villa-cueva-etal-2025-moments}) retain their original licenses and terms of use. Our research-only release is consistent with both the permissive Apache 2.0 terms of Qwen3.5 and the non-commercial, research-oriented distribution of the TVQA-derived TV-MMPC dataset and the audiovisual embedding models.

\section{Use of AI assistants}
We used generative AI assistants for grammatical revision,
stylistic polishing, and reformatting author-written annotation
guidelines into ACL-compliant LaTeX. No sections of the main paper or citations were generated by an AI assistant.

\section{Potential Risks}
The proposed framework predicts speaker and addressee roles given user-provided face snapshots; it does not identify individuals, link faces to real-world identities, or generate content. We therefore identify no risks beyond the potential uneven performance of the pretrained face and speaker encoders across demographic groups. We release our code under a research-only license to encourage academic use.

\section{Annotation Guidelines}
Below, we present the guidelines provided to annotators. These guidelines have been reformatted to fit the ACL format. However, their content remains the same.

\subsection{Annotation Platform}

Annotators watch a set of short films divided into two or three
segments. Their task is to (1) annotate the addressee or addressees of
each utterance and (2) annotate dominance, authority, and polarity
between pairs of characters. Each required annotation is explained
below.

Annotators select clips from the column on the left and complete all
annotations associated with each clip. The platform automatically
stores annotations and displays a progress bar indicating the
completion rate.

Annotations are saved automatically. Nevertheless, annotators are
advised to click \texttt{Save Now} after completing a clip.

A newly selected video may take some time to load. Annotators are
instructed to contact the study administrator if loading problems
persist or if loading takes longer than one or two minutes.

\subsection{Recommended Annotation Flow}

Annotators are instructed to follow this sequence:

\begin{enumerate}
    \item Watch the entire film segment before beginning the
    annotations in order to understand the overall story and character
    dynamics.

    \item Annotate the dyadic relationships between pairs of
    characters.

    \item Proceed utterance by utterance and annotate the addressee or
    addressees of each utterance. The speaker is already annotated.
\end{enumerate}

\noindent
\textbf{Important:} Several video segments may belong to the same
short film, but the dynamics between characters may differ across
segments. Annotators must therefore judge each dyadic relationship
using only the provided segment.

For example, the polarity between characters A and B may be positive
in one segment but negative in another segment from the same film.

\subsection{Conversation Structure: Addressee Estimation}
\label{app:addressee-guidelines}

For each utterance, annotators identify the
\emph{addressee}: \textbf{Who was the intended target of this dialogue
line?} The annotation definition follows the conversation-structure
protocol described by \citet{chang2025multimodal}.

\begin{quote}
\textbf{Addressees are the intended recipients of a dialogue line.}
They are directly addressed and ratified as participants in the
interaction. They are also likely to be visibly attending to the
speaker, who constructs the utterance with those recipients in mind.
An addressee is generally expected to respond to or acknowledge the
utterance in some form.
\end{quote}

The following rules apply:

\begin{itemize}
    \item An utterance may have more than one addressee.

    \item Some utterances may have no addressee. Examples include
    dialogue originating from a television, non-directed speech, and
    non-directed exclamations or curses. In such cases, annotators
    select \texttt{None}.
\end{itemize}

\subsection{Dyadic Social Dynamics}
\label{app:dyadic-guidelines}

Annotators evaluate every \textbf{pair of speakers} who co-occur in a
clip or subclip. For each pair $(X,Y)$, they assign three labels:
\emph{Polarity}, \emph{Conversational Dominance}, and
\emph{Situational Authority}.

Annotators use only evidence from the current clip or subclip,
including dialogue, tone, gaze, body orientation, actions, social
roles, setting, and addressee information. They are instructed not to
use outside plot knowledge or knowledge of the actors' identities.

For pairs of characters who do not interact during the clip,
annotators select the corresponding \texttt{no evidence} options.

\subsubsection{Polarity}

\noindent
\textbf{Question:} What is the affective tone of the relationship
between $X$ and $Y$ in this clip?

\noindent
\textbf{Labels:}
\texttt{Positive},
\texttt{Negative}, or
\texttt{Neutral or Ambiguous}.

\paragraph{Positive.}
This label is used when the pair demonstrates friendliness, affection,
trust, support, cooperation, romantic interest, care, or alliance.
Relevant evidence includes:

\begin{itemize}
    \item helping, comforting, or protecting one another;
    \item friendly joking;
    \item warmth, concern, or encouragement; and
    \item shared goals or cooperation.
\end{itemize}

\paragraph{Negative.}
This label is used when the pair demonstrates hostility, distrust,
resentment, rivalry, fear, contempt, threat, or conflict. Relevant
evidence includes:

\begin{itemize}
    \item insults, accusations, or threats;
    \item visible anger, fear, disgust, or contempt;
    \item coercion, betrayal, or rejection; and
    \item attempts to embarrass, control, or harm the other person.
\end{itemize}

\paragraph{Neutral or Ambiguous.}
This label is used when the interaction is primarily functional,
polite, brief, unclear, or mixed. Relevant evidence includes:

\begin{itemize}
    \item routine exchanges of information;
    \item little direct interaction;
    \item no clear warmth or hostility; and
    \item conflicting positive and negative cues.
\end{itemize}

\noindent
\textbf{Rule of thumb:} Politeness alone does not imply positive
polarity. Disagreement alone does not imply negative polarity unless
it includes hostility, blame, fear, passive-aggressive remarks, or
damage to the relationship.

\subsubsection{Conversational Dominance}

\noindent
\textbf{Question:} Who controls the conversation more in this clip?

\noindent
\textbf{Labels:}
\texttt{X higher},
\texttt{Y higher}, or
\texttt{Tie or Unclear}.

Conversational dominance concerns \textbf{interactional control}, not
only speaking time. Prior work treats dominance as multidimensional,
including topic control, interruptions, sequential control, and amount
of speech.

A speaker has greater conversational dominance when they more often:

\begin{itemize}
    \item initiate or close topics;
    \item ask questions that the other person must answer;
    \item give commands or directives;
    \item interrupt or cut off the other person;
    \item redirect the conversation;
    \item make the other person justify, defend, comply, or stop; or
    \item control who speaks next.
\end{itemize}

Annotators select \texttt{Tie or Unclear} when control is balanced,
shifts back and forth, or cannot be determined from the available
evidence.

\noindent
\textbf{Rule of thumb:} Speaking more frequently is relevant evidence,
but topic control and response control are more important.

\subsubsection{Situational Authority}

\noindent
\textbf{Question:} Who has greater role-based or context-based power
in this situation?

\noindent
\textbf{Labels:}
\texttt{X higher},
\texttt{Y higher}, or
\texttt{Tie or Unclear}.

Situational authority is based on social role, institutional position,
expertise, ownership, territorial control, or control over resources.
This definition follows classic social-power theory, particularly
legitimate, coercive, reward, expert, and informational power.

A speaker has greater situational authority when they are clearly:

\begin{itemize}
    \item a parent or guardian interacting with a child;
    \item a teacher interacting with a student;
    \item a supervisor interacting with an employee;
    \item a police officer, guard, judge, or official interacting with
    a civilian;
    \item a doctor or relevant expert interacting with a patient or
    novice;
    \item a host or homeowner interacting with a guest or intruder; or
    \item the person controlling money, access, permission,
    punishment, safety, or information.
\end{itemize}

Annotators select \texttt{Tie or Unclear} when the characters' roles
are equal, authority is irrelevant to the interaction, authority is
contested, or the clip does not provide sufficient evidence.

\noindent
\textbf{Rule of thumb:} Authority may exist even when a person says
very little. Situational authority should not be confused with
conversational dominance.

\subsection{Additional Clarifications}

\subsubsection{Polarity versus Conversational Dominance}

A speaker may dominate a conversation while maintaining a positive
relationship with the other person.

For example, consider a parent calmly guiding a child:

\begin{itemize}
    \item \textbf{Polarity:} positive or neutral;
    \item \textbf{Conversational dominance:} parent higher; and
    \item \textbf{Situational authority:} parent higher.
\end{itemize}

\subsubsection{Conversational Dominance versus Situational Authority}

A person may dominate a conversation without possessing greater
situational authority.

For example, consider a student aggressively questioning a teacher:

\begin{itemize}
    \item \textbf{Conversational dominance:} student may be higher;
    \item \textbf{Situational authority:} teacher higher.
\end{itemize}

\subsubsection{Polarity versus Situational Authority}

Greater situational authority does not imply negative polarity.

For example, consider a doctor kindly giving instructions to a
patient:

\begin{itemize}
    \item \textbf{Polarity:} positive or neutral;
    \item \textbf{Situational authority:} doctor higher.
\end{itemize}

\end{document}